\documentclass[11pt,a4paper]{article}

\usepackage[T1]{fontenc}
\usepackage[utf8]{inputenc}
\usepackage[margin=1in]{geometry}
\usepackage[numbers,sort&compress]{natbib}

\usepackage{float}
\usepackage{caption}
\usepackage{setspace}
\usepackage{graphicx}%
\usepackage[table]{xcolor}
\usepackage{multirow}%
\usepackage{amsmath,amssymb,amsfonts}%
\usepackage{amsthm}%
\usepackage{mathrsfs}%
\usepackage[title]{appendix}%
\usepackage{textcomp}%
\usepackage{manyfoot}%
\usepackage{booktabs}%
\usepackage{pifont}%
\usepackage{algorithm}%
\usepackage{algorithmicx}%
\usepackage{algpseudocode}%
\usepackage{listings}%
\usepackage{bbm}
\usepackage[edges]{forest}
\usepackage{tikz}
\usetikzlibrary{arrows.meta,positioning,calc,decorations.pathreplacing}
\theoremstyle{plain}%
\theoremstyle{remark}%
\theoremstyle{definition}%
\usepackage[hidelinks]{hyperref}
\begin{document}

\title{Transparent Where It Matters Most:\\
Combining Interpretable and Black-Box AI\\
for High-Stakes Decisions}

\author{%
Albert Dorador\thanks{\href{mailto:dorador-chalar@hec.fr}{dorador-chalar@hec.fr}}
\quad Christophe Pérignon\thanks{Corresponding author: \href{mailto:perignon@hec.fr}{perignon@hec.fr}}
\quad Flore Sentenac\thanks{\href{mailto:sentenac@hec.fr}{sentenac@hec.fr}}\\[0.5em]
\small HEC Paris and Hi! PARIS Center on AI for Science, Business \& Society}
\date{}

\maketitle

\setstretch{1.12}

\begin{abstract}
Artificial intelligence (AI) increasingly supports high-stakes decisions in healthcare, business, education, criminal justice, and other areas of society. To ensure the interpretability of these decisions, leading scholars have advocated systematically replacing black-box AI with inherently interpretable models. However, the substantial predictive gains recently achieved by frontier models, such as tabular foundation models, have increased the performance cost of relying exclusively on inherently interpretable models. In this work, we challenge the conventional view that all high-stakes decisions require the same degree of interpretability. We introduce Adverse Decision Interpretability, the principle that decisions denying access to essential resources or opportunities must be inherently interpretable, whereas favorable decisions need not meet the same requirement. This asymmetry reflects the fact that adverse decisions directly threaten fundamental rights, whereas favorable decisions do not. It is also consistent with regulatory frameworks governing automated decision-making in the European Union and the United States. We operationalize this principle through a sequential model-routing system that combines inherently interpretable and black-box models. Under this system, the interpretable model makes the initial assessment, while the black-box model can overturn provisional adverse decisions but cannot reverse favorable ones. Across six real-world credit-scoring datasets, our approach recovers on average 53.6\% of the predictive performance gap between logistic regression and a leading tabular foundation model, with minimal black-box reliance. Our findings show that interpretable and black-box AI need not compete: they can work together to deliver high predictive performance without sacrificing the interpretability of adverse decisions.
\end{abstract}


\section{Introduction}\label{sec1}
\noindent Artificial intelligence (AI) is increasingly used to support decisions that profoundly affect people's lives. Banks use predictive models to assess credit applications \citep{Baesens2026}, employers to screen job candidates \citep{Raghavan2020}, universities to select students \citep{Chouldechova2026}, healthcare institutions to decide which patients receive specialized treatment \citep{Obermeyer2019}, and criminal justice authorities to assess the risk of reoffending when making parole decisions \citep{GarrettRudin2023}. When an individual is denied access to such essential resources or opportunities, the decision must be justifiable and open to scrutiny. This creates a fundamental challenge: how can institutions benefit from increasingly powerful AI models while preserving the transparency required for consequential decisions?
\medskip

\noindent In a landmark paper titled ``\textit{Stop explaining black box machine learning models for high stakes decisions and use interpretable models instead}", Cynthia Rudin (\cite{Rudin2019}) challenged the widespread practice of explaining opaque AI models using post-hoc interpretability techniques (e.g., SHAP \cite{Lundberg2017}, LIME \cite{Ribeiro2016}). Her case against black-box models in high-stakes settings rests on two key premises. First, post-hoc explanations do not necessarily provide faithful accounts of how complex models reach their predictions. Second, there often exists interpretable models with predictive performance comparable to that of black-box alternatives, an assertion supported by the theory of Rashomon sets \cite{Breiman2001, Semenova2022}.
\medskip

\noindent However, we believe her second premise deserves renewed examination. Recent advances in machine learning, including the emergence of tabular foundation models \citep{Hollmann2025, McElfresh2025, Jingang2026}, have substantially expanded the predictive capabilities of complex AI systems. In some applications, these black-box models significantly outperform the best inherently interpretable alternatives \citep{Baesens2026, Erickson2025}, and this performance gap may widen further as their predictive capabilities continue to improve. Although the theory of Rashomon sets identifies conditions under which comparably accurate simple models  exist, it is unclear whether these conditions hold for these newer model classes.
Under these circumstances, systematically excluding black-box models can come at a substantial cost, especially in high-stakes applications. Favoring interpretability may mean accepting less accurate predictions, potentially resulting in patients being incorrectly denied critical medical treatment or qualified job candidates being overlooked. Conversely, relying on black-box models may prevent institutions from providing faithful explanations to individuals facing adverse decisions. The trade-off between predictive performance and interpretability is therefore becoming increasingly consequential.
\medskip

\noindent We argue that this trade-off can be substantially reduced by recognizing a fundamental asymmetry between favorable and adverse decisions. Denying a patient access to specialized treatment or rejecting a qualified job applicant creates a much stronger need for explanation than granting the corresponding request. More fundamentally, because adverse decisions can directly affect basic human rights, they warrant stricter interpretability requirements than favorable decisions -- a view consistent with current regulatory frameworks, as discussed in the next section.

\section{Adverse Decision Interpretability}\label{sec2}
This asymmetry forms the basis of our proposed principle of \textit{Adverse Decision Interpretability}: all adverse decisions in high-stakes settings must be inherently interpretable, whereas favorable decisions need not meet the same requirement. Under our framework, the focus shifts from making an entire AI system interpretable to ensuring interpretability where it matters most. This principle is consistent with regulatory frameworks that place particular emphasis on explaining consequential adverse decisions. In particular, our principle can facilitate Fundamental Rights Impact Assessments (FRIAs), required under Article 27 of the EU AI Act (Regulation (EU) 2024/1689). These assessments aim to identify potential risks to fundamental rights before certain high-risk AI systems are deployed. Such risks are particularly salient in healthcare, where algorithmic decisions may determine the eligibility of patients for hospital admission, specialized treatments, or organ transplantation. Beyond healthcare, similar requirements apply to certain decisions in other high-stakes domains such as credit scoring, recruitment, and university admissions.
\medskip

\noindent In the European Union, the AI Act classifies AI systems used in certain high-stakes applications such as the ones mentioned above as \textit{high-risk} (Annex III), and establishes a right to explanation for decisions producing adverse effects (Article 86). The GDPR (Regulation (EU) 2016/679) provides additional information rights and safeguards against certain automated decisions that have significant consequences (Articles 13–15 and 22). Broad requirements for adverse decision interpretability are in place in the United States as well (e.g., the Artificial Intelligence Risk Management Framework issued by the National Institute of Standards and Technology, and the Office of Management and Budget Memorandum M-24-10). Domain-specific requirements also exist: the Equal Credit Opportunity Act (15 U.S.C. § 1691(d)(2)) and Regulation B (12 CFR § 1002.9) require creditors to provide specific reasons for credit denials, and Medicare Advantage regulations (42 CFR § 422.568) require specific reasons for denials of medical treatment coverage, including AI-assisted decisions. Similarly, Organ Procurement and Transplantation Network policies require transplant hospitals to provide written explanations when patients are excluded from organ transplant waiting lists.

\section{Methodology}\label{sec3}

\subsection{Model-Routing System}

Hybrid predictive frameworks in which different instances are routed to different models have been proposed in the literature with objectives ranging from minimizing error rates \citep{Wang2021} to reducing computational costs \citep{Wang2018, Mao2025}. In some cases, a second assessment is performed by a human expert \citep{Madras2018, Pugnana2025}. However, these frameworks were not designed to guarantee adverse decision interpretability, potentially limiting their deployment in high-stakes applications.
\medskip

\noindent We contribute to this literature by proposing a model-routing system that guarantees full compliance with adverse-decision interpretability requirements while recovering a significant fraction of the performance gap between white- and black-box models. Let $x \in \mathbb{R}^{d}$ denote the feature vector describing an individual, and let $Y \in \{0,1\}$ denote the binary outcome, where $0$ represents a favorable outcome and $1$ an adverse outcome. The system combines two distinct forecasting models:
\medskip

\noindent \textbf{White-box model:} A transparent decision rule prescribes a decision $d_W(x) \in \{0,1\}$. The white-box model can be a rule-based system that directly determines the decision, or based on a calibrated scoring function $s_W(x) \in [0, 1]$  and a decision threshold $\tau_W^*$, in which case $d_W(x) = \mathbbm{1}\{s_W(x) > \tau_W^*\}$. The threshold can either be chosen to optimize a performance metric of choice (e.g., balanced accuracy, economic cost) on a validation set, or it may be specified externally based on established domain knowledge or expert consensus. 
\medskip

\noindent \textbf{Black-box model:} An opaque, high-performance decision function $d_B(x) \in \{0,1\}$. The decision function can be any classification algorithm, typically a calibrated scoring function $s_B(x) \in [0,1]$ and a threshold $\tau_B^*$. For reasons detailed in the next section, $\tau_B^*$ must satisfy $\tau_B^* \leq \tau_W^*$ and is chosen on a validation set to maximize the performance of the model-routing system conditional on the white-box rule. Consequently, $\tau_B^*$ generally differs from the threshold that would be optimal for the black-box model operating standalone.
\medskip

\noindent The model-routing system functions as follows:
\medskip

\noindent \textbf{Initial assessment:}
    If $d_W(x) = 0$, the individual receives a favorable decision based on the white-box model.
\medskip

\noindent \textbf{Second assessment:}
    If $d_W(x) = 1$, the individual is provisionally assigned an adverse decision and referred to the black-box model for further evaluation:

    \begin{itemize}
        \item[] \textit{Positive override:}
        If $d_B(x)=0$, the provisional adverse decision is overturned, and the individual receives a favorable decision. When the decision rule is score-based, $s_W(x)$ is also replaced by $s_B(x)$ to ensure consistency between decisions and scores.
        \medskip
        \item[] \textit{Confirmed adverse decision:}
        If $d_B(x)=1$, the adverse decision is confirmed. Because the black-box model typically relies on a different inductive bias, its agreement lends additional robustness to the adverse decision.
    \end{itemize}

\noindent We illustrate our model-routing framework in Figure 1. Panel (a) presents the sequential decision process, while Panels (b) and (c) illustrate how the hybrid approach can recover a substantial share of the predictive performance gap between white- and black-box models. Of the four decision regions in Panel (b), only one (the upper-left quadrant) relies exclusively on the white-box model's predictions. In the other three regions, the hybrid system follows the black-box model's decisions, preserving its predictive advantages while ensuring that all adverse decisions remain inherently interpretable. This provides the intuition for the often substantial performance recovery achieved by the hybrid approach shown in Panel (c), derived from the bottom-right quadrant, the only decision region that is not shared with the original white-box model.

\begin{figure}[H]
    \centering
    \makebox[\textwidth][c]{
        \includegraphics[width=\textwidth]{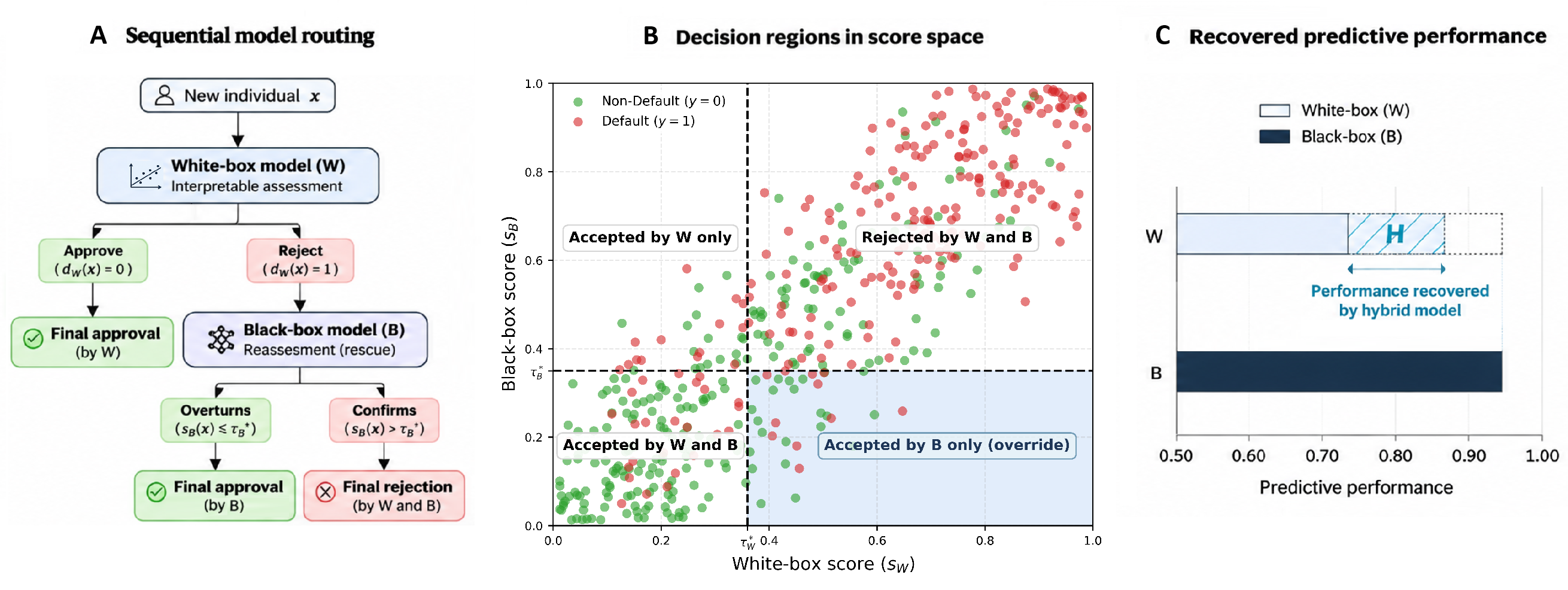}
    }
    \vspace{-10pt}
    \caption{\textbf{Model-routing framework for adverse decision interpretability.} \footnotesize Panel (a) displays the sequential model-routing system. Panel (b) illustrates when black-box predictions overturn provisional adverse decisions (bottom-right quadrant) while preserving the inherent interpretability of all final adverse decisions. Panel (c) illustrates the models' compliance with the Adverse Decision Interpretability principle and the predictive performance gap between the white-box and black-box models, as well as the performance recovered by the hybrid approach (H).}
    \label{fig:model_routing}
\end{figure}
\vspace{-13pt}

\subsection{Properties}\label{sec3.2}

\noindent Our model-routing system satisfies five core properties that we argue are essential to ensure regulatory compliance, preserve the coherence of the decision-making process, and limit the risks associated with black-box overrides:
\medskip

\noindent
\textbf{(1) Interpretability}: \textit{All adverse decisions are inherently interpretable.} A final adverse decision can occur only if the interpretable white-box model assigns an adverse decision ($d_W(x)=1$). Consequently, every adverse decision can be explained directly by using the white-box model's decision rules, coefficients, or other inherently interpretable decision mechanism.
\medskip

\noindent \textbf{(2) Independence}: \textit{The white-box model is specified and trained as if it were solely responsible for achieving the task’s objective. } Its training and tuning are guided by its standalone performance, without accounting for the possibility of subsequent intervention by a black-box model. Its decision rule, therefore, remains unchanged when integrated into the hybrid system. Without this requirement, a white-box model could be deliberately designed to reject everyone, formally satisfying interpretability while effectively delegating all decisions to the black-box model downstream.

\medskip

\noindent \textbf{(3) Agreement}: \textit{All adverse decisions are supported by both models.} A final adverse decision occurs only when the white-box model assigns an adverse decision ($d_W(x)=1$) and the black-box model does not override it ($s_B(x)>\tau_B^*$).
\medskip

\noindent \textbf{(4) Consistency} (score-based models only): \textit{Every individual receiving an adverse decision has a strictly less favorable score than every individual receiving a favorable decision.} This is a consequence of the $\tau_B^* \leq \tau_W^*$ constraint (see proof in Appendix \ref{secA_proof}).
\medskip

\noindent \textbf{(5) Bounded overrides} (score-based models only): \textit{All black-box overrides receive a score no higher than the maximum score the white-box allows for favorable decisions.} By enforcing $\tau_B^* \leq \tau_W^*$, the white-box model independently sets a bound on the maximum score than any favorable decision under the hybrid framework can receive. If higher scores are indicative of a higher probability of an adverse event, then this property bounds the risk associated with overrides to that of the white-box.
\medskip

\noindent The first three properties work together to improve upon current practice. Currently, regulatory compliance in high-stakes applications relies on standalone white-box models whose adverse decisions are taken as final. In contrast, our framework preserves the exact same white-box baseline, but introduces a second-chance mechanism. Because every final rejection originates from the white-box model, its rationale is transparent. Moreover, approval by the white-box model is sufficient to guarantee approval under the hybrid system.
\medskip

\noindent By design, our model-routing system increases the approval rate relative to a standalone white-box model, thereby expanding access to a critical resource or opportunity. However, a natural concern is that these additional favorable decisions could degrade the performance of the system (e.g., raising the proportion of defaults in a loan portfolio). The design of the system addresses this concern: (i) the black-box model is tuned to optimize a given performance metric at the system level and (ii) Property (5) controls the override mechanism. In addition, our hybrid model may also indirectly improve other performance metrics, provided that they also display an initial performance gap (see Section \ref{sec4.2}).
\medskip

\noindent Lastly, because ground-truth outcomes are fixed across models, overturning provisional rejections necessarily shifts error rates in opposite directions: relative to the standalone white-box model, the false negative rate (FNR) of the hybrid model can only increase or remain unchanged as additional applicants are approved, while its false positive rate (FPR) decreases or remains unchanged.

\vspace{-0.5em}

\subsection{Capacity constraint}

\noindent Operational \textit{capacity constraints} may restrict the total number of favorable decisions (e.g., hospital bed availability, a budget limit, or university cohort size). In such cases, the five properties above can no longer all be guaranteed. For instance, if more individuals receive a favorable decision from at least one of the two models than capacity allows, some of them must be turned down, and these adverse decisions are not supported by both models, violating Property (3). We argue that Properties (1) and (2) are the most important: the first is the principle of Adverse Decision Interpretability itself, and the second prevents it from being artificially satisfied. We therefore propose a procedure that preserves both. The white-box model first selects individuals up to the capacity limit; if capacity remains, the black-box model may then add individuals to this initial selection. By construction, black-box overrides never replace an individual selected by the white-box model.

\vspace{-0.5em}

\section{Application to Credit Scoring}\label{sec4}

\subsection{Context, Data, Models, and Methodology}

\noindent Credit scoring is a natural application of our approach: banks and fintech firms process large volumes of applications, increasingly rely on machine learning models \citep{Baesens2026}. Moreover, these institutions face strict regulatory requirements to explain adverse decisions, as discussed in Section \ref{sec2}.
In Table \ref{tab:results}, we consider six datasets widely used to benchmark credit scoring models \citep{Baesens2026, Hue2026, Munnell1996} (see Appendix \ref{secA_preprocessing} for preprocessing details).
\medskip

\noindent As a white-box representative, we chose standard logistic regression due to its longstanding use in credit scoring. As our black-box representative, we selected TabICLv2 \citep{Jingang2026}, a fully-open source tabular foundation model that achieves state-of-the-art predictive performance on the TabArena benchmark \citep{Erickson2025}, with particularly strong results in credit scoring applications \citep{Baesens2026}. %
Both standalone models are fitted and evaluated independently, without enforcing the hybrid model's routing constraint ($\tau_B^* \le \tau_W^*$), to ensure a fair comparison with the baselines.
\medskip

\noindent Consistent with real-world credit-scoring practice, we evaluate model performance by accounting for the relative cost ($C$) of false negatives (FN), i.e., incorrectly classifying an individual as creditworthy, to false positives (FP), i.e., incorrectly classifying an individual as non-creditworthy. We define the average misclassification cost as $(FP + C \cdot FN) / n$, where $n$ denotes the sample size. We use an asymmetric cost setting ($C=10$), reflecting the fact that, in credit scoring, approved applicants who subsequently default are substantially more costly to lenders than incorrectly rejected applicants \citep{Lessmann2015}.
\medskip

\noindent Each dataset is partitioned by stratified 5-fold cross-validation into train (80\%) and test (20\%) sets. As is common in the stacking literature \citep{Breiman1996}, stratified inner 5-fold cross-validation partitions are introduced within the train sets to tune the classification thresholds of the white- and black-box models to maximize out-of-sample performance. The full train sets are used to fit the final models that are evaluated on the test sets. We repeat the entire evaluation process 10 times, each with a different seed ($1, \ldots, 10$).

\setlength{\tabcolsep}{4pt}
\begin{table}[h]
\captionsetup{skip=8pt}
\captionsetup{width=1\textwidth}
\caption{
    {\footnotesize Mean economic cost across six credit-scoring datasets with sample size $n$ and $p$ variables, evaluated by 10-times-repeated 5-fold cross-validation under a cost ratio of 10. Values in bold denote a \textit{non}-statistically significant difference with TabICL, while $\dagger$ indicates statistical significance relative to Logistic.}}
\label{tab:results}%

\renewcommand{\arraystretch}{1.5}
\centering
\resizebox{\textwidth}{!}{%
\begin{tabular}{llccccccc}
\hline
\rowcolor{gray!20}
Dataset & $n$ & $p$ & Default & Logistic & TabICL & Hybrid & Recovery & Overrides\\
\hline
\href{https://archive.ics.uci.edu/dataset/27/credit+approval}{Australian Credit} & 653 & 15 & 44.5\% & 0.425 & 0.368 & \textbf{0.381}$\dagger$ & 77.0\% & 9 (6.6\%)\\
\rowcolor{gray!20}
\href{https://cran.r-project.org/web/packages/Ecdat/index.html}{Boston HMDA} & 2,380 & 10 & 12.0\% & 0.536 & 0.515 & \textbf{0.525}$\dagger$ & 53.9\% & 19 (3.9\%)\\
\href{https://github.com/hi-paris/XPER/tree/main/XPER/datasets/XPER_car_loan}{XPER Car Loan} & 7,440 & 8 & 20.0\% & 0.685 & 0.672 & \textbf{0.681} & 28.7\% & 44 (3.0\%)\\
\rowcolor{gray!20}
\href{https://www.kaggle.com/datasets/thedevastator/predicting-co-branded-credit-card-defaults-in-re}{Cobranded} & 14,505 & 41 & 20.2\% & 0.568 & 0.555 & \textbf{0.560}$\dagger$ & 63.2\% & 87 (3.0\%)\\
\href{https://archive.ics.uci.edu/dataset/350/default+of+credit+card+clients}{Taiwan Credit} & 30,000 & 20 & 22.1\% & 0.728 & 0.679 & 0.705$\dagger$ & 47.3\% & 531 (8.9\%)\\
\rowcolor{gray!20}
\href{https://www.hackerearth.com/problem/machine-learning/bank-fears-loanliness/}{HackerEarth50}     & 50,000 & 31 & 19.5\% & 0.631 & 0.355 & 0.489$\dagger$ & 51.6\% & 2,480 (24.8\%)\\
\hline
\end{tabular}%
}
\end{table}

\subsection{Results and Discussion}\label{sec4.2}

\noindent As shown in Table \ref{tab:results}, TabICLv2 outperforms logistic regression in all datasets, and the differences are statistically significant at the usual $\alpha=0.05$ level (see Appendix \ref{secA_stat} for more details on the statistical methodology). Across datasets, the median and mean performance differences between the two models are 5.6\% and 18.1\%, respectively, which is substantial given the size of the global lending market. In this context, our proposed hybrid model recovers between 28.7\% and 77.0\% of the performance difference (an average of 53.6\%) between standalone logistic regression and TabICLv2. In four cases, we cannot reject the null hypothesis of equal performance between TabICL and our hybrid model (in bold). Conversely, the performance improvement of our hybrid model over logistic regression is statistically significant in five of the six cases ($\dagger$).
\medskip

\noindent Beyond the primary economic performance metric that the hybrid model is designed to optimize, we also report FNR, FPR, ROC-AUC, and Brier scores (see Appendix \ref{secA_additional}). As mentioned in Section \ref{sec3.2}, the hybrid model trades, by design, a higher FNR for a lower FPR. This tradeoff results in a net gain despite the higher cost of false negatives in credit scoring. Brier score and ROC-AUC  also tend to show slight improvements over the standalone white-box model, showing that selectively overturning rejections may indirectly improve ranking and calibration as well.
\medskip

\begin{figure}[htbp]
    \centering
    \includegraphics[width=0.85\textwidth]{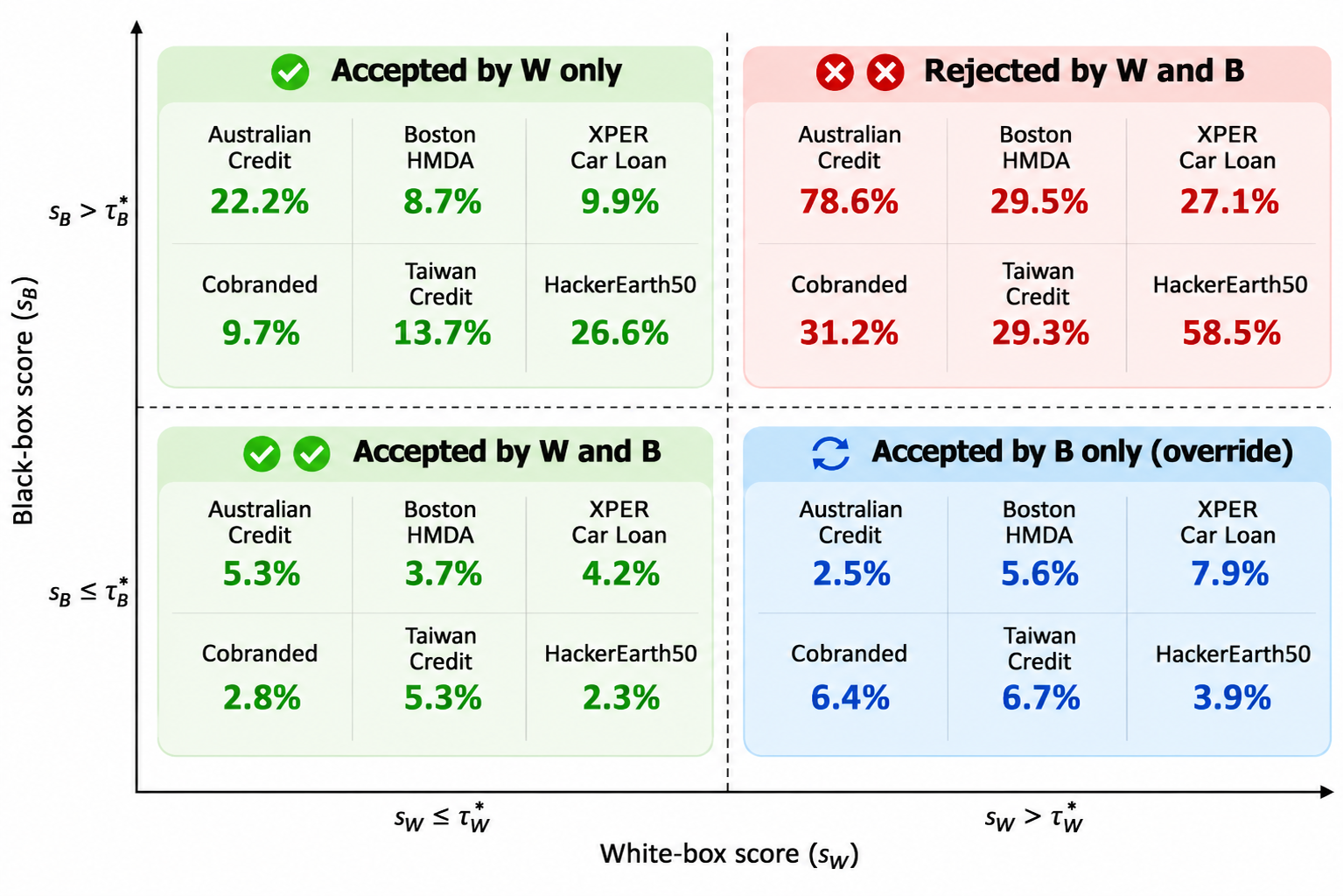}
    \caption{\textbf{Default rates across decision regions.} \footnotesize Each quadrant defines a joint acceptance-rejection region for the white-box ($W$) and black-box ($B$) models and reports empirical default rates across the six datasets.}

    \label{fig:default_rates}
\end{figure}

\noindent  Importantly, our hybrid framework is designed to mitigate any additional default risk from overriding white-box rejections by imposing $\tau_B^* \le \tau_W^*$. This has two positive effects. First, black-box intervention is limited to a small minority of applicants, typically under 10\% (see the last column of Table~\ref{tab:results}), which implies the hybrid model enjoys the exact same inherent interpretability as the white-box model for the vast majority of decisions, including all rejections. Second, the risk profile of the applicants rescued is kept within that of the existing portfolio, as Figure~\ref{fig:default_rates} shows. Indeed, rescued applicants exhibit default rates of $2.5\%-7.9\%$, which is substantially lower than those of applicants accepted by the white-box model alone ($8.7\%-26.6\%$) and comparable to consensus approvals ($2.3\%-5.3\%$). These results also reveal a clear risk stratification: consensus regions isolate clear-cut borrowers, whereas disagreement regions capture more ambiguous profiles where model functional form changes the decision. In such ambiguous cases, the black-box model turns out to be more accurate. 

\section{Conclusion}\label{sec13}

\noindent Interpretable and black-box AI models need not compete -- they can join forces. The key is to recognize that in high-stakes settings not all decisions require the same degree of interpretability. We formalize this insight through the principle of Adverse Decision Interpretability, which requires decisions denying access to essential resources or opportunities to be inherently interpretable, whereas favorable decisions need not be. We operationalize this principle through a sequential model-routing system in which an interpretable model makes the initial assessment, while a more powerful black-box model can overturn provisional adverse decisions but can never reverse favorable ones. Across six credit-scoring datasets, this approach recovers a substantial share of the performance gap between logistic regression and a leading tabular foundation model, while ensuring that all final adverse decisions remain inherently interpretable.
\medskip

\noindent Our proposed algorithm should be viewed as a starting point rather than a definitive solution. Its simplicity illustrates how models with different levels of interpretability and predictive performance can be combined within a single decision-making system that guarantees all adverse decisions have a transparent explanation. Future research may develop more sophisticated routing mechanisms, tailored to specific applications and institutional constraints, that may recover an even larger share of the performance gap while preserving full adverse decision interpretability.
\medskip

\noindent Perhaps the most important contribution of our framework is its ability to harness future advances in AI. As new generations of models achieve increasingly high predictive performance, the cost of relying exclusively on white-box models will continue to grow. Rather than forcing institutions to choose between transparency and predictive power, our framework provides a foundation for collaboration among models with different strengths. The future of trustworthy AI may lie not in choosing the single best model, but in designing how different models can best work together.
\vfill

\section*{Acknowledgments}
 This work is supported by Hi! PARIS, the ANR/France 2030 program (ANR-23-IACL-0005). We are grateful to Christophe Hurlin, Stéfano Lovo, and Tjeerd de Vries for their comments.
\newpage

\bibliographystyle{unsrtnat}
\singlespacing
\bibliography{references}
\newpage
\begin{appendices}
\counterwithin{figure}{section}
\counterwithin{table}{section}
\counterwithin{equation}{section}
\renewcommand{\thefigure}{\thesection\arabic{figure}}
\renewcommand{\thetable}{\thesection\arabic{table}}
\renewcommand{\theequation}{\thesection\arabic{equation}}

\section{Additional Empirical Results}\label{secA_additional}

\setlength{\tabcolsep}{4pt}
\begin{table}[h]
\captionsetup{skip=8pt}
\captionsetup{width=1\textwidth}
\caption{
    {\footnotesize Mean ROC-AUC, Brier score, False Positive and Negative Rates of Logistic (L) and Hybrid (H) models across six credit-scoring datasets evaluated by 10-times-repeated 5-fold cross-validation under a cost ratio of 10. Lower is better in all metrics except ROC-AUC, where higher is better.}}
\label{tab:additional_results}%

\renewcommand{\arraystretch}{1.5}
\centering
\resizebox{\textwidth}{!}{%
\begin{tabular}{lcccccccc}
\hline
\rowcolor{gray!20}
Dataset & AUC-L & AUC-H & Brier-L & Brier-H & FPR-L & FPR-H & FNR-L & FNR-H\\
\hline
\href{https://archive.ics.uci.edu/dataset/27/credit+approval}{Australian Credit} & 0.921 & 0.926 & 0.106 & 0.102 & 0.333 & 0.216 & 0.054 & 0.058\\
\rowcolor{gray!20}
\href{https://cran.r-project.org/web/packages/Ecdat/index.html}{Boston HMDA} & 0.812 & 0.814 & 0.078 & 0.078 & 0.287 & 0.246 & 0.237 & 0.258\\
\href{https://github.com/hi-paris/XPER/tree/main/XPER/datasets/XPER_car_loan}{XPER Car Loan} & 0.763 & 0.763 & 0.137 & 0.137 & 0.642 & 0.607 & 0.086 & 0.097 \\
\rowcolor{gray!20}
\href{https://www.kaggle.com/datasets/thedevastator/predicting-co-branded-credit-card-defaults-in-re}{Cobranded} & 0.825 & 0.825 & 0.123 & 0.122 & 0.556 & 0.521 & 0.062 & 0.071\\
\href{https://archive.ics.uci.edu/dataset/350/default+of+credit+card+clients}{Taiwan Credit} & 0.768 & 0.772 & 0.137 & 0.137 & 0.724 & 0.618 & 0.074 & 0.101\\
\rowcolor{gray!20}
\href{https://www.hackerearth.com/problem/machine-learning/bank-fears-loanliness/}{HackerEarth50} & 0.833 & 0.878 & 0.108 & 0.100 & 0.435 & 0.139 & 0.144 & 0.193\\
\hline
\end{tabular}%
}
\end{table}

\section{Proof of scoring consistency}\label{secA_proof}

\begin{proof}
Partition the pool of evaluated individuals into favorable and adverse decisions $\mathcal{F} \cup \mathcal{A} = \mathcal{F}_{\text{W}} \cup \mathcal{F}_{\text{B}} \cup \mathcal{A}_{\text{W}}$, where the equality follows from noting that favorable decisions may come from either the white- or the black-box model, while adverse decisions always originate from the white-box model (even if a subset of them are shared by the black-box model). 
\medskip

\noindent Let the hybrid scoring function $S_i$ for the $i$-th individual be defined as:
$$S_i = \begin{cases} s_{B, i} & \text{if } i \in \mathcal{F}_{\text{B}} \\ s_{W, i} & \text{otherwise} \end{cases}$$
where $\mathcal{F}_{\text{B}} = \{i \mid (s_{W, i} > \tau_W^*) \land (s_{B, i} \le \tau_B^*)\}$. By enforcing $\tau_W^* \geq \tau_B^*$ during threshold tuning:
\medskip

\noindent a) Score upper bound in favorable cohort ($\mathcal{F}$):
$$\max_{i \in \mathcal{F}} S_i = \max\left( \max_{j \in \mathcal{F}_{\text{W}}} s_{W, j} \, , \; \max_{k \in \mathcal{F}_{\text{B}}} s_{B, k} \right) \le \max(\tau_W^*, \tau_B^*) = \tau_W^*$$

\noindent b) Score lower bound in adverse cohort ($\mathcal{A}_{\text{W}}$):
$$\min_{a \in \mathcal{A}_{\text{W}}} S_a = \min_{a \in \mathcal{A}_{\text{W}}} s_{W, a} > \tau_W^*$$
Combining both results above we obtain:
$$\max_{i \in \mathcal{F}} S_i \le \tau_W^* < \min_{a \in \mathcal{A}_{\text{W}}} S_a$$
Therefore:
$$\forall i \in \mathcal{F}, \forall a \in \mathcal{A}_{\text{W}}: \quad S_i < S_a$$
Thus, by enforcing $\tau_W^* \geq \tau_B^*$ (sufficient condition), every individual receiving an adverse decision by the hybrid system has a strictly less favorable (higher) score than every individual receiving a positive decision.
\end{proof}

\noindent
\small {Indeed, a hybrid framework that does not enforce condition $\tau_B^* \le \tau_W^*$ would allow the possibility of having rejected applicants with a more favorable (lower) score than some approved ones, which would immediately raise fairness concerns. Furthermore, if in a certain context scores are indicative of risk (as in credit scoring), such a system would raise safety concerns too, as it might approve riskier applicants ahead of safer ones. As a concrete example, consider the diagram below. Despite $s_W(x_i) < s_B(x_j)$, only applicant $j$ would be approved by such a hybrid system (via black-box override).}
\medskip

\begin{tikzpicture}[>=stealth, thick, remember picture]
    \draw[->] (0,0) -- (11,0)
        node[right] {$s_W$};

    \draw (0,0.12) -- (0,-0.12) node[below] {$0$};
    \draw (10,0.12) -- (10,-0.12) node[below] {$1$};

    \foreach \x in {3.5,5}
        \fill[red] (\x,0) circle (2.5pt);

    \draw (3.5,0) -- (3.5,0)   
        node[below] {$i$};

    \draw (5,0) -- (5,0)   
        node[below] {$j$};    

    \draw[decorate,
    decoration={brace, mirror, amplitude=5pt}]
    (0,-0.65) -- (2.98,-0.65)
    node[midway, below=8pt] {Favorable Decision};

    \draw[decorate,
    decoration={brace, mirror, amplitude=5pt}]
    (3.02,-0.65) -- (10,-0.65)
    node[midway, below=8pt] {Adverse Decision};

    \draw (3,0.12) -- (3,-0.12)
        node[below] {$\tau_W^*$};
\end{tikzpicture}

\bigskip

\begin{tikzpicture}[>=stealth, thick, remember picture]
    \draw[->] (0,0) -- (11,0)
        node[right] {$s_B$};

    \draw (0,0.12) -- (0,-0.12) node[below] {$0$};
    \draw (10,0.12) -- (10,-0.12) node[below] {$1$};

    \foreach \x in {5.5}
        \fill[green!50!black] (\x,0) circle (2.5pt);
        \coordinate (BBpoint) at (1.79,0);

    \foreach \x in {7}
        \fill[red] (\x,0) circle (2.5pt);

    \draw (7,0) -- (7,0)   
        node[below] {$i$};

    \draw (5.5,0) -- (5.5,0)   
        node[below] {$j$};     

    \draw[decorate,
    decoration={brace, mirror, amplitude=5pt}]
    (0,-0.65) -- (5.98,-0.65)
    node[midway, below=8pt] {Favorable Decision};

    \draw[decorate,
    decoration={brace, mirror, amplitude=5pt}]
    (6.02,-0.65) -- (10,-0.65)
    node[midway, below=8pt] {Adverse Decision};

    \draw (6,0.12) -- (6,-0.12)
        node[below] {$\tau_B^*$};
\end{tikzpicture}
\medskip

\noindent
\small {Enforcing $\tau_B^* \le \tau_W^*$ ensures that a situation like the one in the diagram above cannot occur, as all black-box overrides have a score that is no higher than that of any white-box rejection.}

\vspace{1cm}
\section{Statistical Methodology}\label{secA_stat}

This appendix details the statistical procedures employed for model calibration and multiplicity testing control across our empirical evaluations.

\subsection*{\small C1. Score Calibration}

Calibration is essential to ensure the scores that each model in the hybrid system outputs are comparable and can be integrated as part of a unified scoring system. Whenever said scores yield a Spiegelhalter $z$-statistic exceeding 1.96 in absolute value, the null hypothesis of perfect calibration is rejected at the usual $5\%$ significance level, and the model in question is calibrated by choosing the method that yields the lowest log loss in 5-fold cross-validation. Candidate methods to calibrate the black-box model are Platt scaling, Beta scaling, and isotonic regression, while in the case of the white-box model (logistic regression) only Platt scaling is considered as it is the only method whose effect can be fully reversed for interpretation purposes.

\subsection*{\small C2. Testing Statistical Significance}
For each dataset, we evaluate models using 5-fold cross-validation repeated over ten random seeds (corresponding to the first ten positive integers), reflecting common practice \cite{Hollmann2025}. Because repeated splits of a fixed dataset share training and test observations across folds and seeds, the 50 fold-seed evaluations are not independent draws, and overlap corrections such as the Nadeau-Bengio adjustment \cite{Nadeau2003} are only first-order approximations. Instead, to avoid inter-fold dependence and reduce within-seed variance, we average performance metrics across the 5 folds within each seed to obtain ten paired seed-level observations per dataset.
\medskip

\noindent To accommodate this smaller sample size without assuming Gaussianity on bounded or skewed differences in economic cost, we test each pairwise model comparison within each dataset using the two-sided Wilcoxon signed-rank test \cite{Wilcoxon1945}. Across all pairwise tests in the benchmark suite (three for each dataset, hence 18 in total), we apply Holm's step-down procedure \cite{Holm1979} to control the family-wise error rate at the usual $\alpha = 0.05$ level.
\medskip

\section{Data Preprocessing}\label{secA_preprocessing}

To avoid confounding the results of our proposed framework with other ancillary factors, data preprocessing is limited to the minimum necessary for a meaningful analysis. Following standard practice \citep{Baesens2026}, categorical variables are one-hot encoded, and numerical variables are standardized to zero mean and unit variance. Standardization facilitates the convergence of the optimization solver used to estimate the logistic regression coefficients (Limited-memory BFGS algorithm).
\medskip

\noindent Observations with missing values in at least one of the variables are excluded to avoid confounding with the choice of missing value imputation method.
\medskip

\noindent The following protected attributes are removed to reflect legal constraints in various jurisdictions: race, gender, marital status, and age. In this way, the results reported in this paper are more likely to transfer to real-world settings that forbid the use of protected attributes in credit scoring, facilitating adoption.
\medskip

\noindent Sample size ($n$) and dimensionality ($p$) values shown in Table \ref{tab:results} already account for the exclusion of missing values and protected attributes.

\end{appendices}

\end{document}